\pdfoutput=1
\documentclass[11pt,a4paper]{article}
\usepackage[margin=2.5cm]{geometry}
\usepackage{amsmath,amssymb,amsthm,mathtools,graphicx,booktabs,enumitem,xcolor,url,array}
\usepackage[numbers,sort&compress]{natbib}
\usepackage[colorlinks,linkcolor=blue!50!black,citecolor=blue!50!black,urlcolor=blue!50!black,filecolor=blue!50!black]{hyperref}

\graphicspath{{./}}
\newtheorem{theorem}{Theorem}[section]
\newtheorem{lemma}[theorem]{Lemma}
\newtheorem{proposition}[theorem]{Proposition}

\newtheorem{fact}[theorem]{Fact}
\theoremstyle{definition}
\newtheorem{definition}[theorem]{Definition}
\newtheorem{example}[theorem]{Example}
\newtheorem{question}[theorem]{Question}
\theoremstyle{remark}
\newtheorem{remark}[theorem]{Remark}
\newcommand{\R}{\mathbb{R}}
\newcommand{\Q}{\mathbb{Q}}
\newcommand{\nz}{\not\equiv 0}
\newcommand{\T}{^{\mathsf T}}
\newcommand{\mT}{^{-\mathsf T}}
\newcommand{\Gz}{G_0}
\newcommand{\diag}{\operatorname{diag}}
\newcommand{\rank}{\operatorname{rank}}

\newcommand{\spn}{\operatorname{span}}
\newcommand{\cG}{\mathcal{G}}
\newcommand{\HSP}{H_{\mathrm{SP}}(A,B)}
\newcommand{\HM}{H_{\mathrm{M}}}
\newcommand{\plain}[1]{\par\smallskip\noindent\colorbox{black!6}{\parbox{0.97\linewidth}{\small\textbf{In plain words.} #1}}\par\smallskip}

\title{Uniqueness of shallow Kolmogorov--Arnold networks:\\
sparse nodes, few inputs, and exact reconstruction}
\author{Marco Fronzi\\[3pt]
\small School of Physics, The University of Sydney, Sydney, NSW 2006, Australia}
\date{December 2026}

\begin{document}
\maketitle

\begin{abstract}
A shallow Kolmogorov--Arnold network (KAN) with $m$ hidden nodes computes
$F(x)=\sum_{q=1}^m\Phi_q\bigl(\sum_{p=1}^n\phi_{q,p}(x_p)\bigr)$. Its functions can be read as a law only if $F$
fixes them up to the natural gauge. For $n\ge2m$ this holds under two non-degeneracy conditions, and $2m$ is sharp
(earlier work, revised; proved here). New results: (1) Under non-degeneracy conditions, uniqueness for sparse
nodes (few inputs each) from one pair of input blocks. (2) Two nodes, three inputs, under non-degeneracy
conditions: uniqueness (proofs: Supplement) if one outer function is not an exponential polynomial, or if both are exponential plus a
nonzero linear term and the network avoids an explicit family (computer-assisted). Exact witnesses: outer-function and
family conditions are needed. (3) With the hypotheses of (1), on exact data, an eigenvalue problem,
closed formulas and one-dimensional integrals return the network up to gauge from $F(x^0)$, first and
off-diagonal second derivatives at two points $x^0,x^1$ and along the $n$ coordinate lines through $x^0$, and the gradient
along a path from $x^0$ to each point where the outer functions are evaluated.
\end{abstract}

\setcounter{tocdepth}{1}
\begingroup\small\renewcommand{\addvspace}[1]{}\tableofcontents\endgroup

\section{Introduction}\label{sec:intro}

\paragraph{The question.} A KAN \cite{LiuKAN2025} is trained on data and fits a function $F$ well. We then look
inside: we plot the inner and outer functions and try to recognise a formula. This makes sense only if the inside
is \emph{determined by $F$}. If two different networks give the same $F$, the plots mean nothing. Some changes are
always possible and harmless: swap two hidden nodes; stretch and shift a hidden coordinate and undo this inside the
outer function; move a constant from one outer function to another. These changes form the \emph{gauge group}
$\Gz$. ``Unique'' always means ``unique up to $\Gz$''.

\paragraph{What is known.} Our earlier work \cite{Fronzi2026} proved uniqueness up to $\Gz$ for $n\ge2m+2$, when no
outer function is a polynomial of degree $\le2$ and three disjoint input blocks satisfy a rank condition. Its
revised version \cite{FronziStampfl2026rev}, which is submitted, proves: if $n\ge2m$, no outer function is a polynomial of degree $\le2$, and each input enters the $m$
nodes in $m$ independent ways, then the network is unique up to $\Gz$ (Theorem~\ref{thm:M}); and the bound $2m$
cannot be lowered (Proposition~\ref{prop:sharp}). We recall them in Section~\ref{sec:setting} as context; no proof
in this paper uses them. The two lemmas of the revised version that we use are reproduced with
their proofs in Appendix~\ref{app:paper1}, Theorem~\ref{thm:M} follows from Theorem~\ref{thm:R1ID} below, and
Proposition~\ref{prop:sharp} is proved in Appendix~\ref{app:paper1}.

\paragraph{What is new here.}
\begin{itemize}[itemsep=1pt]
\item \emph{Sparse nodes} (Section~\ref{sec:sparse}). In physical laws a node often uses a few inputs only. Then the
independence condition of Theorem~\ref{thm:M} fails. Theorem~\ref{thm:R1ID} replaces it by conditions on one pair of
input blocks (both of full rank, and a non-degeneracy condition on one of them), asks that no outer function be
affine, allows one quadratic outer function, and allows $C^2$ competitors on sub-boxes (proof in
Appendix~\ref{app:R1ID}). It also implies Theorem~\ref{thm:M}.
\item \emph{Two nodes with few inputs} (Section~\ref{sec:twonode}). At $n=3=2m-1$ uniqueness depends on the type of
the outer functions. We give the picture for $m=2$: two uniqueness theorems (Theorems~\ref{thm:n3}
and~\ref{thm:explin}, under (A4$_2$) and, for Theorem~\ref{thm:n3}, (A2); proofs in Sections~\ref{app:webs} and~\ref{app:explin} of the Supplementary Material; the proof of Theorem~\ref{thm:explin} is
computer-assisted, by exact Gr\"obner-basis computations), exact witnesses of failure, and a new proof of the case
$n\ge4$ (Section~\ref{app:hessian} of the Supplementary Material).
\item \emph{Exact reconstruction} (Section~\ref{sec:R}). Under the hypotheses of Theorem~\ref{thm:R1ID} and on exact
data, linear algebra and one-dimensional integrals return the network up to $\Gz$, without any fit
(Theorem~\ref{thm:R1}, Appendix~\ref{app:R}). The inner functions use $\nabla F$ and the off-diagonal second
derivatives of $F$ at two base points $x^0,x^1$ and along the $n$ coordinate lines through $x^0$. The outer functions,
at the hidden coordinates of a point $x$, use in addition $F(x^0)$ and $\nabla F$ along a path from $x^0$ to $x$. This
construction also proves Theorem~\ref{thm:R1ID}.
\end{itemize}

\paragraph{The one idea.} For two different inputs $p\ne r$ the mixed derivative does not see the
curvature of the inner functions:
\[
\partial_p\partial_rF=\sum_{q=1}^m\Phi_q''(z_q)\,\phi_{q,p}'(x_p)\,\phi_{q,r}'(x_r).
\]
So, off its diagonal, the Hessian of $F$ has the form $U\T D\,U$ with $U$ an $m\times n$ matrix. A block that avoids
the diagonal has rank at most $m$. With $2m$ inputs there is room for one $m\times m$ block that avoids the diagonal
(Figure~\ref{fig:blocks}). The hidden diagonal can be recovered from a rank condition (Lemma~\ref{lem:FORCE}),
and two evaluation points then separate the nodes by one eigenvalue problem (Lemma~\ref{lem:EIG}).

\plain{If the network is unique, we can also compute it. We take derivatives of $F$ at two points and along the
coordinate lines through one of them, and the gradient along paths from that point; we solve one small eigenvalue
problem and integrate functions of one variable. Every network that represents $F$
must reproduce the result of this computation, and this is how uniqueness is proved.}

\section{Setting and known results}\label{sec:setting}

\paragraph{Boxes and points.} $\Omega=I_1\times\dots\times I_n$ is a product of nonempty open intervals, $m\ge1$
(the interesting case is $m\ge2$), $[n]=\{1,\dots,n\}$. An \emph{$m$-set} is a subset of $[n]$ with $m$ elements.
For $x\in\Omega$, $p\in[n]$ and $y\in I_p$, $x[p\leftarrow y]$ is $x$ with its $p$-th coordinate replaced by $y$;
for $T\subseteq[n]$, $x[T\leftarrow y]$ likewise, and $x_T=(x_p)_{p\in T}$. ``$f\nz$'' means that $f$ is not
identically zero on its connected domain.

\paragraph{Networks.} A network with at most $m$ nodes is $\Xi=(\psi_{j,p},\Psi_j)_{j\le m,\,p\le n}$, padded with
zero nodes, with hidden coordinates $w_j(x)=\sum_p\psi_{j,p}(x_p)$ and function $F_\Xi=\sum_j\Psi_j(w_j)$. The
pointwise identities of Sections~\ref{sec:tool} and~\ref{sec:R} hold for $\psi_{j,p}\in C^2(I_p)$ and
$\Psi_j\in C^2$ on an open interval containing $w_j(\Omega)$; we call such a network a \emph{$C^2$ network}.
Two classes of competitors occur, and each statement says which one it uses: Definition~\ref{def:gauge},
Theorem~\ref{thm:M} and Section~\ref{sec:twonode} are about \emph{analytic} competitors, as in
\cite{Fronzi2026,FronziStampfl2026rev}; Theorem~\ref{thm:R1ID} allows $C^2$ competitors. We write
$v_{j,p}=\psi_{j,p}'$, $V(x)=(v_{j,p}(x_p))$ ($m\times n$; column $p$ depends on $x_p$ only),
$\gamma_j(x)=\Psi_j''(w_j(x))$, $D_\gamma=\diag\gamma$, $N_\Xi(x)=(\Psi_j'(w_j(x)))_j$, and call
\[K_\Xi(x):=V(x)\T D_\gamma(x)V(x)\qquad(n\times n,\ \text{symmetric, rank}\le m)\]
the \emph{core} of $\Xi$. For the reference network $\Theta=(\phi_{q,p},\Phi_q)$, always real analytic, with $\Phi_q$
defined on an open interval $J_q$ containing $z_q(\Omega)$, we write
$u_{q,p}=\phi_{q,p}'$, $U$, $z_q$, $\alpha_q=\Phi_q''(z_q)$, $D_\alpha$, $N=(\Phi_q'(z_q))_q$ and $K_\Theta=U\T D_\alpha U$.
For a set $S$ of inputs, $U_S=[U_p]_{p\in S}$ collects the columns in $S$.

\begin{definition}[Gauge and identifiability]\label{def:gauge}
$\Gz$ acts on networks by: a permutation $\pi$ of the nodes; affine changes of the hidden coordinates realised by
$\psi_{\pi(q),p}=\lambda_q\phi_{q,p}+\beta_{q,p}$ with $\lambda_q\ne0$; and outer functions composed with the inverse
affine map and shifted, $\Psi_{\pi(q)}(\lambda_qs+\beta_q)=\Phi_q(s)+d_q$ with $\beta_q=\sum_p\beta_{q,p}$ and
$\sum_qd_q=0$. Every element of $\Gz$ preserves the function. A node $j$ of a network $\Xi$ is \emph{genuine} if it
is not a padded zero node and $\Psi_j''\circ w_j\not\equiv0$. $\Theta$ is \emph{identifiable} on $\Omega$ if every
\emph{analytic} network $\Xi$ with at most $m$ nodes and $F_\Xi=F_\Theta$ on $\Omega$ has $m$ genuine nodes and lies in
$\Gz\cdot\Theta$, the inner relations holding on $I_p$ and the outer relations on $z_q(\Omega)$.
\end{definition}

\paragraph{Hypotheses on $\Theta$.} Each statement lists the ones it uses.
\begin{itemize}[leftmargin=3.4em,itemsep=1pt]
\item[(A1$'$)] $\Phi_q''\nz$ on $J_q$ for every $q$. \emph{(No outer function is affine.)}
\item[(A2)] $\Phi_q'''\nz$ for every $q$. \emph{(No outer function is a polynomial of degree $\le2$.)}
\item[(Q)] At most one $\Phi_q$ is a polynomial of degree $\le2$.
\item[(A4$_m$)] For every input $p$, the functions $1,\phi_{1,p},\dots,\phi_{m,p}$ are linearly independent on
$I_p$. \emph{(Each input enters the $m$ nodes in $m$ genuinely different ways.)}
\item[] \emph{Valid pair:} disjoint $m$-sets $A,B$ with $\det U_A\nz$ and $\det U_B\nz$.
\item[(IND$_A$)] $\Delta_{A\setminus\{a\}}\nz$ for every $a\in A$, where\\
$\Delta_S(x):=\det\bigl[N(x)\,\big|\,D_\alpha(x)U_S(x_S)\bigr]$ for an $(m-1)$-set $S$.
\end{itemize}
We put $\HSP:=$ (A1$'$) $+$ (Q) $+$ ``$(A,B)$ is a valid pair'' $+$ (IND$_A$), and $\HM:=$ $n\ge2m$ $+$ (A2) $+$
(A4$_m$). In \cite{FronziStampfl2026rev} the hypotheses (A1$'$), (A2), (A4$_m$) are called (H2$'$), (H2), (H3).

\paragraph{General position.} Real-analytic functions on a connected open set form an integral domain. Finitely many
of them that are $\nz$ are simultaneously nonzero on a dense open subset. A function analytic on an interval that
vanishes on a subinterval vanishes identically. We use these facts without comment.

\subsection{Known results}\label{sec:paper1}

The next two statements are from the submitted revised version \cite{FronziStampfl2026rev} of \cite{Fronzi2026}
(which proves uniqueness for $n\ge2m+2$ under (A2) and a rank condition on three input blocks), in its wording. No
proof in this paper depends on them; Theorem~\ref{thm:M} is proved again in Section~\ref{sec:sparse}, and
Proposition~\ref{prop:sharp} in Appendix~\ref{app:paper1}.

\begin{theorem}[Theorem M: identifiability for $n\ge2m$]\label{thm:M}
Let $m\ge2$ and $n\ge2m$, and let $\Theta$ be an analytic KAN with $m$ hidden nodes on $\Omega$ satisfying
\textup{(A2)} and \textup{(A4$_m$)}. Then $\Theta$ is identifiable: every analytic network with at most $m$ nodes
and the same function on $\Omega$ has $m$ genuine nodes and lies in $\Gz\cdot\Theta$.
\end{theorem}

\begin{proposition}[Sharpness at $n=2m-1$]\label{prop:sharp}
For every $m\ge2$ there is an analytic KAN with $m$ hidden nodes on $(1,2)^{2m-1}$ that satisfies \textup{(A2)} and
\textup{(A4$_m$)} and is not identifiable: its function has a representation with $m$ hidden nodes that is not in its
$\Gz$-orbit.
\end{proposition}

The counterexamples have exponential outer functions and logarithmic inner functions.

\section{Mixed derivatives}\label{sec:tool}

The identities in this section hold for every network with $C^2$ functions; no hypothesis is needed.

\begin{lemma}[Hessian identity]\label{lem:H}
If $F=F_\Xi$ on an open box $\Omega'$, then on $\Omega'$
\[\nabla F=V\T N_\Xi,\qquad \partial_p\partial_rF=(K_\Xi)_{pr}=\sum_j\gamma_j\,v_{j,p}v_{j,r}\quad(p\ne r).\]
In particular, for disjoint $R,C\subseteq[n]$ the block $X[R,C]:=(\partial_p\partial_rF)_{p\in R,r\in C}$ equals
$V_R\T D_\gamma V_C$, the same block of the core.
\end{lemma}
\begin{proof}
$\partial_p\Psi_j(w_j)=\Psi_j'(w_j)v_{j,p}$, and $\partial_rv_{j,p}(x_p)=0$ for $r\ne p$, so
$\partial_r\partial_p\Psi_j(w_j)=\gamma_jv_{j,p}v_{j,r}$.
\end{proof}

\begin{figure}[!htb]\centering\includegraphics[width=0.66\linewidth]{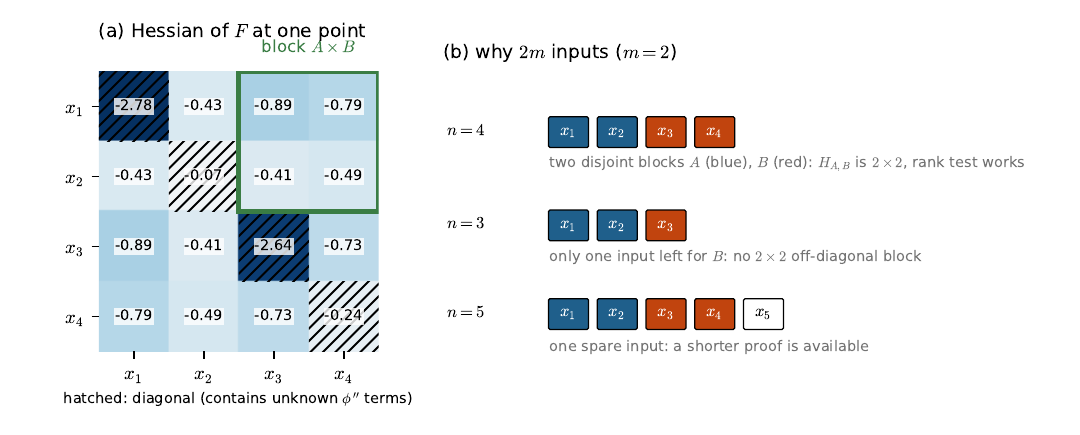}
\caption{(a) The Hessian of the example $F=3\sin(z_1/3)+\log z_2$ with $z_1=x_1^2+x_2+x_3^2+2x_4$,
$z_2=x_1+x_2^2+x_3+x_4^3/3$, at the point $(1.3,1.6,1.2,1.7)$. The hatched diagonal entries depend on the curvature
of the inner functions and cannot be used directly. The block $A\times B$ with $A=\{1,2\}$, $B=\{3,4\}$ avoids the
diagonal. (b) With $n=2m$ inputs there is exactly room for two disjoint blocks of $m$ inputs.}\label{fig:blocks}
\end{figure}

We write $g=\nabla F$ and $X(x)_{pr}=\partial_p\partial_rF(x)$ for $p\ne r$. The diagonal of the Hessian contains the
extra term $\sum_j\Psi_j'(w_j)\psi_{j,p}''$, which differs between networks. So the diagonal of the core is
\emph{hidden}. The blocks $X[R,C]$ with $R\cap C=\emptyset$ are computed from $F$ alone and are the same for every
network that represents $F$ (Figure~\ref{fig:blocks}).

\begin{lemma}[Rank]\label{lem:RK}
If $F=F_\Xi$ on $\Omega'$ for a network with at most $m$ nodes, then on $\Omega'$
\[\rank[K_\Xi(x)\,|\,g(x)]\le m.\]
\end{lemma}
\begin{proof} $[K_\Xi\,|\,g]=V\T[D_\gamma V\,|\,N_\Xi]$ and $V$ has $m$ rows. \end{proof}

\begin{lemma}[Block rank and Cauchy--Binet]\label{lem:CB}
Let $R,C$ be disjoint with $|R|=|C|=s\le m$. Then, for $F=F_\Theta$,
\[\det X[R,C]=\sum_{Q\subseteq[m],\,|Q|=s}\ \prod_{q\in Q}\alpha_q\;\det U_{Q,R}\,\det U_{Q,C},\]
where $U_{Q,R}$ is the submatrix of $U$ with rows $Q$ and columns $R$. If $s>m$, then $\det X[R,C]=0$ for every
function with a representation by at most $m$ nodes.
\end{lemma}
\begin{proof}
$X[R,C]=U_R\T D_\alpha U_C$ (Lemma~\ref{lem:H}) and the Cauchy--Binet formula. If $s>m$ the product factors through
$\R^m$.
\end{proof}

\section{Sparse nodes}\label{sec:sparse}

If a node ignores an input, some $\phi_{q,p}$ is constant and (A4$_m$) fails. The next theorem replaces (A4$_m$) by
conditions on one pair of input blocks, and (A2) by (A1$'$)$+$(Q).

\begin{theorem}[Sparse uniqueness]\label{thm:R1ID}
Let $n\ge2m$ and let $\Theta$ be analytic on $\Omega$ and satisfy $\HSP$. Let $\Omega'=\prod_pI'_p\subseteq\Omega$ be an
open box, and let $\Xi=(\psi_{j,p},\Psi_j)$ be any network with at most $m$ nodes \emph{defined on $\Omega'$ only}:
$\psi_{j,p}\in C^2(I'_p)$ and $\Psi_j\in C^2$ on an open interval containing $w_j(\Omega')$, such that $F_\Xi=F_\Theta$ on
$\Omega'$.
Then there are a permutation $\sigma$ and constants $\lambda_q\ne0$, $\beta_{q,p}$, $d_q$ with $\sum_qd_q=0$ such that
\[\psi_{\sigma(q),p}=\lambda_q\phi_{q,p}+\beta_{q,p}\ \text{ on the $p$-th side of }\Omega',\qquad
\Psi_{\sigma(q)}\Bigl(\lambda_qt+\sum_p\beta_{q,p}\Bigr)=\Phi_q(t)+d_q\ \text{ on }z_q(\Omega'),\]
and every node of $\Xi$ is genuine. If moreover $\Xi$ is analytic on $\Omega$ (and $F_\Xi=F_\Theta$ on $\Omega'$ only),
the relations hold on $\Omega$. In particular $\Theta$ is identifiable (Definition~\ref{def:gauge}), and hereditarily so:
the same holds with $\Omega$ replaced by any open sub-box.
\end{theorem}

\plain{One pair of disjoint blocks of inputs, each block ``full rank'' for the hidden layer, plus one
non-degeneracy condition on one side, is enough for uniqueness. No condition is needed on the other inputs, so nodes
may ignore most inputs.}

The proof (Appendix~\ref{app:R1ID}) computes the network from derivatives of $F$ by the construction of
Section~\ref{sec:R}, and this computation gives the same answer for every network that represents $F$.

\begin{fact}\label{fact:HM}
$\HM$ implies $\HSP$ for every ordered pair $(A,B)$ of disjoint $m$-sets.
\end{fact}
\begin{proof}
(A2) implies (A1$'$), and no $\Phi_q$ is a polynomial of degree $\le2$, so (Q) holds. By Lemma~\ref{lem:GM}
(consequence (a); it uses (A4$_m$)), $\det U_A\nz$ for every $m$-set $A$, so every pair of disjoint $m$-sets is valid.
By Lemma~\ref{lem:IND} ($n\ge2m-1$, (A1$'$) and (A4$_m$)), $\Delta_S\nz$ for every $(m-1)$-set $S$, so (IND$_A$) holds.
Both lemmas are from \cite{FronziStampfl2026rev}; they are reproduced with proofs in Appendix~\ref{app:paper1}.
\end{proof}
So Theorem~\ref{thm:R1ID} and Fact~\ref{fact:HM} give Theorem~\ref{thm:M} (take $\Omega'=\Omega$ and $\Xi$ analytic),
and extend it to $C^2$ competitors defined on sub-boxes.

\begin{example}[Disjoint supports]\label{ex:disjoint}
Let node $q$ depend only on the inputs in $S_q$, with $u_{q,p}\nz$ for every $p\in S_q$, the $S_q$ pairwise disjoint,
and $|S_q|\ge2$. Choose $a_q\ne b_q$ in $S_q$ and put $A=\{a_q\}$, $B=\{b_q\}$. Then $U_A$ and $U_B$ are diagonal up
to order, and a direct computation gives $c_a=\pm\det U_B\cdot\Phi_q'(z_q)\prod_{r\ne q}\alpha_ru_{r,a_r}$ for
$a=a_q$ (with $c_a$ as in Lemma~\ref{lem:FORCE}(ii)), so (IND$_A$) and (IND$_B$) hold under (A1$'$). With (Q), $\HSP$
holds.
\end{example}

\begin{example}[Two monomials]\label{ex:III2}
The effective potential $F=-x_1x_2/x_3+x_4^2/(2x_2x_3^2)$ on $(0,\infty)^4$ (law III2 of Section~\ref{sec:exact}) is
a sum of two monomials: $z_1=\log x_1+\log x_2-\log x_3$, $z_2=2\log x_4-\log x_2-2\log x_3$, $\Phi_1=-\exp$,
$\Phi_2=\frac12\exp$. It satisfies $\HSP$ with $A=\{1,4\}$, $B=\{2,3\}$: $\det U_A=2/(x_1x_4)$,
$\det U_B=-3/(x_2x_3)$, $\Delta_{\{4\}}=-x_1x_4/x_3^3$ and $\Delta_{\{1\}}=x_4^2/(2x_3^3)$ (exact;
\path{exploration/verify_uniqueness_examples.py}), and (A1$'$), (Q) hold for exponential outer functions. It is
reconstructed exactly by a ratio variant of the construction of Section~\ref{sec:R} (Section~\ref{sec:exact}).
\end{example}

\paragraph{Why the hypotheses are needed.} The bound $n\ge2m$ is implicit in a valid pair and cannot be lowered in
general (Proposition~\ref{prop:sharp}; for $m=2$ see also Proposition~\ref{prop:emult}). (Q) cannot be dropped: for
$z_1=x_1+x_2$, $z_2=x_3+x_4$ and any $c^2+s^2=1$, $z_1^2+z_2^2=(cz_1+sz_2)^2+(-sz_1+cz_2)^2$. If $cs\ne0$, the right
side is a two-node network that is not in $\Gz\cdot\Theta$, because $cz_1+sz_2$ is not affine in $z_1$ or in $z_2$.
This is the rotation example of \cite{Fronzi2026} (Example ``Rotation''), there stated for any $z_1,z_2$ with
$1,z_1,z_2$ linearly independent. If (IND$_A$) fails on both sides of every valid pair, we have no result
(Section~\ref{sec:limits}).

\section{Two hidden nodes with few inputs}\label{sec:twonode}

For $m=2$ and $n\ge4$ uniqueness holds under (A2) and (A4$_2$) (Theorem~\ref{thm:n4} below). At $n=3$ it can fail
under the same hypotheses (Proposition~\ref{prop:emult}). Here we ask which networks with $m=2$ are unique at $n=3$.
Throughout this section all functions are real analytic, and a competitor is any real-analytic network with at most
two nodes. The proofs of Theorems~\ref{thm:n4}, \ref{thm:n3} and~\ref{thm:explin} are in the Supplementary
Material, whose numbers carry the prefix~S; Section~\ref{sec:twoproofs} sketches them.

\subsection{Setting and hypotheses}

We use (A2), (A4$_2$) (written (A4) in this section), and:
\begin{enumerate}[leftmargin=3.4em]
\item[(A6)] At least one of $\Phi_1,\Phi_2$ is not an exponential polynomial, that is, it satisfies no nontrivial
linear differential equation with constant coefficients.
\end{enumerate}

\begin{definition}[Multiplicative family]\label{def:emult}
Let $n=3$. We write $\Theta\in E_{\mathrm{mult}}$ if there are constants $\kappa_q,C_q\ne0$, $\alpha_q,\beta_q$ and,
for each $p$, constants $k_p\ne0$ and $c_p$ such that
\[
\Phi_q(t)=C_qe^{\kappa_qt}+\alpha_qt+\beta_q\quad(q=1,2),\qquad
e^{\kappa_2\phi_{2,p}}=k_p\,e^{\kappa_1\phi_{1,p}}+c_p\quad(p=1,2,3).
\]
\end{definition}

\subsection{Results}

\begin{theorem}[Four or more inputs]\label{thm:n4}
Let $n\ge4$, $m=2$, and assume \textup{(A2)} and \textup{(A4)}. Then $\Theta$ is identifiable.
\end{theorem}

This is the case $m=2$ of Theorem~\ref{thm:M} \cite{FronziStampfl2026rev}; we give a different proof
(Section~\ref{app:hessian} of the Supplementary Material), which does not use Theorem~\ref{thm:M}. Exponentials, polynomials of degree at least
three and trigonometric functions are all allowed as outer functions.

\begin{theorem}[Three inputs, generic outer function]\label{thm:n3}
Let $n=3$, $m=2$, and assume \textup{(A2)}, \textup{(A4)} and \textup{(A6)}. Then $\Theta$ is identifiable.
\end{theorem}

Hypothesis (A6) cannot simply be dropped at $n=3$: the next two results give counterexamples with exponential outer
functions.

\begin{proposition}[The multiplicative family]\label{prop:emult}
On $\Omega=(1,2)^3$,
\[
x_1x_2x_3+(x_1+1)(x_2+1)(x_3+1)
=2\prod_{p=1}^3\bigl(x_p+\tfrac12\bigr)+\sum_{p=1}^3\bigl(\tfrac12x_p+\tfrac14\bigr).
\]
The left side is $F_\Theta$ with $\phi_{1,p}=\log x_p$, $\phi_{2,p}=\log(x_p+1)$ and $\Phi_1=\Phi_2=\exp$, so
$\Theta\in E_{\mathrm{mult}}$ and $\Theta$ satisfies \textup{(A2)} and \textup{(A4)}. The right side is a competitor
with $\psi_{1,p}=\log(x_p+\frac12)$, $\Psi_1=2\exp$, $\psi_{2,p}=\frac12x_p+\frac14$ and $\Psi_2(s)=s$. It is not in
$\Gz\cdot\Theta$, since its second outer function is affine. The same holds for $\Phi_q(t)=e^t+\alpha t$ with any
$\alpha\in\R$: the extra terms $\alpha\sum_p\bigl(\log x_p+\log(x_p+1)\bigr)$ are additive and are absorbed into
$\psi_{2,p}$.
\end{proposition}

The identity is checked by expanding both sides. It is the case $m=2$ of the construction behind
Proposition~\ref{prop:sharp} in \cite{FronziStampfl2026rev} (proof in Appendix~\ref{app:paper1}), with the nodes $(\lambda_1,\lambda_2,\mu_1)=(0,1,\frac12)$
and the identity divided by~2. New here are the variant with $\alpha$ and the family $E_{\mathrm{mult}}$.

\begin{proposition}[Exceptions outside $E_{\mathrm{mult}}$; witness W1]\label{prop:w1}
Let $\Omega=(1,2)^3$ and $T=x_1x_2x_3$.
\begin{enumerate}[label=\textup{(\alph*)}]
\item Let $\phi_{1,p}=\log x_p$, $\Phi_1(t)=\frac15e^{t}+\frac23e^{2t}$, $\phi_{2,p}=\log(x_p+\frac53x_p^2)$,
$\Phi_2(t)=\frac95e^{t}$. Then
\[
F_\Theta=T\Bigl[\tfrac15+\tfrac23T+\tfrac95\prod_p\bigl(1+\tfrac53x_p\bigr)\Bigr]=\prod_p(x_p+x_p^2)+\prod_p(x_p+2x_p^2),
\]
and the right side is a competitor with $\psi_{1,p}=\log(x_p+x_p^2)$, $\psi_{2,p}=\log(x_p+2x_p^2)$ and
$\Psi_1=\Psi_2=\exp$. Both brackets equal $2+3e_1+5e_2+9e_3$, where $e_k$ are the elementary symmetric polynomials of
$x_1,x_2,x_3$.
\item $\Theta$ and the competitor both satisfy \textup{(A2)} and \textup{(A4)}, neither lies in $E_{\mathrm{mult}}$,
and the competitor is not in $\Gz\cdot\Theta$: no competitor node is an affine function of $z_1$ or $z_2$.
\end{enumerate}
In particular, the competitor is a network with two exponential outer functions, with \textup{(A2)} and \textup{(A4)}
and outside $E_{\mathrm{mult}}$, that is not identifiable at $n=3$; so is $\Theta$.
\end{proposition}
\begin{proof}[Proof of \textup{(b)}]
The inner functions do not depend on $p$, and $W(f,g):=f'g''-f''g'$ is the Wronskian of $1,f,g$. At $x_p=\frac32$,
$W(\phi_{1,p},\phi_{2,p})=\frac{80}{1323}$ and $W(\psi_{1,p},\psi_{2,p})=-\frac8{225}$, so (A4) holds; (A2) is clear.
For $\Phi=Ce^{\kappa t}+\alpha t+\beta$ one has $\Phi'''^2-\Phi''\Phi''''\equiv0$, while for $\Phi_1$ this expression
is $-\frac8{15}e^{3t}$; so $\Theta\notin E_{\mathrm{mult}}$. The competitor has $\Psi_1=\Psi_2=\exp$, which forces
$\kappa_1=\kappa_2=1$ in Definition~\ref{def:emult}; the relation there would make $1$, $x_p+x_p^2$, $x_p+2x_p^2$
linearly dependent, but their Wronskian is $2$. Finally, $\psi=\lambda\phi+\beta$ implies $W(\psi,\phi)\equiv0$. At
$x_p=\frac32$, $W(\psi_{j,p},\phi_{q,p})$ equals $-\frac{16}{225}$, $-\frac{832}{33075}$, $-\frac1{18}$, $\frac2{189}$ for
$(j,q)=(1,1),(1,2),(2,1),(2,2)$. All values are exact (\path{exploration/verify_uniqueness_examples.py}).
\end{proof}

\begin{remark}[Mechanism]\label{rem:tensor}
In Proposition~\ref{prop:w1} each $e^{\phi_{q,p}}$ lies in the span of $x_p$ and $x_p^2$, so $F_\Theta$ is a
$2\times2\times2$ tensor. $\Theta$ writes it as a sum of \emph{three} rank-one terms (two from node~1, one from
node~2); the competitor uses \emph{two} real rank-one terms. A real $2\times2\times2$ tensor is a sum of at most two
real rank-one terms whenever its Cayley hyperdeterminant is positive \cite[Prop.~5.9 (arXiv version), due to Kruskal
and ten Berge]{deSilvaLim2008}; here it equals $1$. Positivity is an open condition, so we \emph{expect} these
exceptions to fill an open set of parameters within the exponential families. We have not proved this, because it
also needs (A4) and positivity of the logarithm arguments to hold along the perturbation.
\end{remark}

The exceptions above have outer functions without a linear part. A linear part removes them.

\begin{theorem}[Three inputs, exponential plus linear]\label{thm:explin}
Let $n=3$, $m=2$, assume \textup{(A4)}, and let
\[\Phi_q(t)=C_qe^{\kappa_qt}+\alpha_qt+\beta_q,\qquad C_q\kappa_q\alpha_q\ne0\quad(q=1,2).\]
If $\Theta\notin E_{\mathrm{mult}}$, then $\Theta$ is identifiable.
\end{theorem}

Hypothesis (A2) holds automatically here. The proof is computer-assisted (Section~\ref{sec:twoproofs}). Both linear
parts are needed.

\begin{proposition}[One linear part is not enough; witness W2]\label{prop:w2}
On $\Omega=(1,2)^3$ let
\[
z_1=\log x_1+\log x_2+\log\frac{x_3}{1+e^{x_3}},\qquad z_2=\log(x_1+1)+\log(x_2+1)+\log x_3,
\]
$\Phi_1(t)=e^t+\frac12t$ and $\Phi_2(t)=e^t$. Put $w_1=z_1+x_3$, $w_2=\log(2x_1+1)+\log(x_2+\frac12)+\log x_3$,
$\Psi_1(t)=-e^t+\frac12t$ and $\Psi_2(t)=e^t$. Then $\Phi_1(z_1)+\Phi_2(z_2)=\Psi_1(w_1)+\Psi_2(w_2)$ on $\Omega$. The
network $\Theta$ satisfies \textup{(A2)} and \textup{(A4)}, is not in $E_{\mathrm{mult}}$, and the competitor is not
in $\Gz\cdot\Theta$.
\end{proposition}
\begin{proof}
$e^{z_1}+e^{w_1}=x_1x_2x_3$, $\frac12(z_1-w_1)=-\frac12x_3$ and $e^{z_2}-e^{w_2}=x_3\bigl(\frac12-x_1x_2\bigr)$. The
sum of the three differences is $0$. The relation of Definition~\ref{def:emult} fails at $p=3$, because $x_3$ is not
an affine function of $x_3/(1+e^{x_3})$. Finally, for either permutation of the nodes, $\Gz$ would make $w_1$ an
affine function of $z_1$ or of $z_2$. But $w_1-\lambda z_1$ is nonconstant for every $\lambda$ (its $x_1$-derivative
is $(1-\lambda)/x_1$, and for $\lambda=1$ it is $x_3$), and so is $w_1-\lambda z_2$ (its $x_1$-derivative is
$1/x_1-\lambda/(x_1+1)$, which is not identically zero). The exact checks are in
\path{exploration/verify_uniqueness_examples.py}.
\end{proof}

Table~\ref{tab:twonode} collects the results. With three inputs and exponential-polynomial outer functions, a
trained network should therefore not be read as a unique law without a further check.

\begin{table}[ht]\centering\small
\begin{tabular}{@{}llll@{}}\toprule
Inputs & Outer functions & Result & Statement\\\midrule
$n\ge4$ & any, with (A2) & identifiable & Thm.~\ref{thm:n4} ($=$ Thm.~\ref{thm:M}, $m=2$)\\
$n=3$ & one not exponential polynomial & identifiable & Thm.~\ref{thm:n3}\\
$n=3$ & both $Ce^{\kappa t}+\alpha t+\beta$, $\alpha\ne0$ & identifiable if $\notin E_{\mathrm{mult}}$ & Thm.~\ref{thm:explin}\\
 & & can fail in $E_{\mathrm{mult}}$ & Prop.~\ref{prop:emult}\\
$n=3$ & one linear part only & can fail outside $E_{\mathrm{mult}}$ & Prop.~\ref{prop:w2} (W2)\\
$n=3$ & sums of exponentials, no linear part & can fail outside $E_{\mathrm{mult}}$ & Prop.~\ref{prop:w1} (W1)\\\bottomrule
\end{tabular}
\caption{Two hidden nodes, all functions analytic, (A4) assumed. Witnesses W1, W2 are exact identities.}\label{tab:twonode}
\end{table}

\begin{question}\label{q:n3exact}
For $n=3$, describe exactly the networks with exponential-polynomial outer functions that are not identifiable.
\end{question}

\subsection{How the proofs work}\label{sec:twoproofs}

\paragraph{Theorem~\ref{thm:n4} (Section~\ref{app:hessian} of the Supplementary Material).} Both networks share the off-diagonal part of the
Hessian (Lemma~\ref{lem:H}). For two disjoint pairs of inputs, which exist only when $n\ge4$, the Cauchy--Binet
formula (Lemma~\ref{lem:CB}) makes the derivative columns of the competitor a constant linear mix of those of
$\Theta$, up to one scalar function per input, and these functions are then shown to be constant. At $n=3$ the
argument fails (Remark~\ref{hes:rem:n3}).

\paragraph{Theorem~\ref{thm:n3} (Section~\ref{app:webs} of the Supplementary Material).} On a coordinate plane, the four hidden coordinates of the
two networks define a planar web. Take $\Phi_a$ not an exponential polynomial. A bound on the additive functional
relations of the web (Lemma~\ref{web:lem:5}; cf.\ \cite[Thm.~2.2.8]{PereiraPirio2011}) and a counting argument over
the three coordinate planes show that some competitor node is affine in $z_a$; a one-node lemma then gives the gauge.

\paragraph{Theorem~\ref{thm:explin} (Section~\ref{app:explin} of the Supplementary Material).} The linear parts reduce the problem to
exponential-polynomial outer functions, and the identity $F_\Xi=F_\Theta$ splits into a tensor identity and one
logarithmic identity per input. The residues of the logarithmic terms must cancel, and a case analysis forces a
competitor node to be affine in $z_1$ or $z_2$. \emph{The proof is computer-assisted:} one step
(Lemma~\ref{exl:lem:CPOLY}) rests on exact Gr\"obner-basis computations over $\Q$ and has no separate hand argument;
Section~\ref{exl:sec:computer} lists the computations and what they cover. One fact is quoted: an exponential
polynomial with finitely many complex zeros has the form $P(t)e^{ct}$ (Hadamard's factorisation theorem
\cite{Conway1973}).

\section{Exact reconstruction}\label{sec:R}

We are given a function $F$ and a number $m$, with $n\ge2m$. The construction uses only $F(x^0)$, the gradient
$g=\nabla F$ and the off-diagonal second derivatives $X_{pr}=\partial_p\partial_rF$ ($p\ne r$), as follows; then linear
algebra and one-dimensional integrals. (a) $g$ and $X$ at two base points $x^0,x^1$ and along the $n$ coordinate
lines $t\mapsto x^0[p\leftarrow t]$ give the inner derivatives pointwise and, by integrals along the lines, the inner
functions. (b) The outer functions at the hidden coordinates of a point $x$ need, in addition, $F(x^0)$ and $g_A$
along a path in $\Omega$ from $x^0$ to $x$ (Lemma~\ref{lem:OUT}). Data on the lines alone give $\hat\Phi_j$ only on the
values of $\hat z_j$ on the lines, which in general do not fill $\hat z_j(\Omega)$. No optimisation is used, and the
diagonal of the Hessian is not used. Proofs are in Appendix~\ref{app:R}.

\subsection{Forcing the hidden diagonal}

\begin{lemma}[Forcing]\label{lem:FORCE}
Let $a\in[n]$, $C$ an $m$-set and $S$ an $(m-1)$-set, with $\{a\}$, $C$, $S$ pairwise disjoint. For $t\in\R$ let
$Z_a(t;x)$ be the $(m+1)\times(m+1)$ matrix with rows indexed by $C$ then $a$, columns by $S$ then $a$ then ``$g$'',
entries $X_{rc}(x)$ for $r\ne c$, $g_r(x)$ in column $g$, and $t$ at position $(a,a)$, the only diagonal position in
it. Put
\begin{align*}c_a(x)&:=\det Z_a(1;x)-\det Z_a(0;x)=-\det\bigl[X[C,S](x)\,\big|\,g_C(x)\bigr],\\
d_a(x)&:=-\det Z_a(0;x)/c_a(x)\qquad\text{if }c_a(x)\ne0.\end{align*}
\begin{enumerate}[label=\textup{(\roman*)},itemsep=1pt]
\item If $F=F_\Xi$ near $x$ for some network with at most $m$ nodes and $c_a(x)\ne0$, then $(K_\Xi)_{aa}(x)=d_a(x)$.
\item For $F=F_\Theta$: $c_a=(-1)^m\det U_C(x_C)\cdot\Delta_S(x)$.
\end{enumerate}
\end{lemma}

The number $d_a(x)$ is computed from $F$ alone; by (i) it is the same for every network that represents $F$. For a
valid pair $(A,B)$ and $a\in A$ we always take $C=B$, $S=A\setminus\{a\}$. We write $K[A,A](x)$ for the $m\times m$
matrix with $d_a(x)$ on the diagonal and $X_{ab}(x)$ off the diagonal, and $K[A,\cdot](x)$ for the $m\times n$ matrix
with $K[A,A](x)$ in the columns $A$ and $X[A,[n]\setminus A](x)$ in the others.

\subsection{The eigen-step, for every representing network}

The defining conditions of the construction are conditions on $F$ only:
\begin{itemize}[leftmargin=3.4em,itemsep=1pt]
\item[(D1)] $c_a(x^0)\ne0$ and $c_a(x^1)\ne0$ for all $a\in A$;
\item[(D2)] $\det K[A,A](x^0)\cdot\det K[A,A](x^1)\cdot\det X[A,B](x^0)\ne0$;
\item[(D3)] $M:=K[A,A](x^0)K[A,A](x^1)^{-1}$ has $m$ simple real eigenvalues;
\item[(D4)] at $y$, for $p\notin A$ and $x=x^0[p\leftarrow y]$: $c_a(x)\ne0$ for all $a\in A$ and $\det K[A,A](x)\ne0$;
\item[(D5)] at $y$, for $a\in A$ and $x=x^0[a\leftarrow y]$: $c_a(x)\ne0$ and $\det X[A,B](x)\ne0$.
\end{itemize}
The two base points always satisfy $x^1_A=x^0_A$.

\begin{lemma}[Certification]\label{lem:CERT}
Let $\Xi$ be a network with at most $m$ nodes ($C^2$) and $F=F_\Xi$ on an open box $\Omega'\subseteq\Omega$, and let
$x^0,x^1\in\Omega'$ with $x^1_A=x^0_A$.
\begin{enumerate}[label=\textup{(\roman*)},itemsep=1pt]
\item If $c_a(x)\ne0$ for all $a\in A$, then $d_a(x)=(K_\Xi)_{aa}(x)$, so $K[A,A](x)=V_A(x_A)\T D_\gamma(x)V_A(x_A)$.
\item If \textup{(D1)} holds at $x^0,x^1$ and $\det K[A,A](x^1)\ne0$, then $V_A(x^0_A)$ and $D_\gamma(x^1)$ are invertible and
\[M=V_A(x^0_A)\T\,D_\gamma(x^0)D_\gamma(x^1)^{-1}\,V_A(x^0_A)\mT.\]
\item If moreover $M$ has $m$ simple eigenvalues and $T$ is any matrix of eigenvectors (columns, any order and scale),
then $T=V_A(x^0_A)\T\Pi\Sigma$ for a permutation matrix $\Pi$ ($\Pi e_j=e_{\pi(j)}$) and an invertible diagonal
$\Sigma$. Hence for every $x\in\Omega'$ with $x_A=x^0_A$ at which $K[A,\cdot](x)$ is defined,
$P(x):=T^{-1}K[A,\cdot](x)=\Sigma^{-1}\Pi\T D_\gamma(x)V(x)$; row $j$ of $P(x)$ is
$\sigma_j^{-1}\gamma_{\pi(j)}(x)\nabla w_{\pi(j)}(x)$.
\end{enumerate}
\end{lemma}

No property of $\Xi$ beyond $C^2$ and at most $m$ nodes is used, and the conditions are evaluated on $F$. This is
what gives Theorem~\ref{thm:R1ID}: one eigenvalue problem separates the nodes of every representing network at once.

\paragraph{The good set.} For $x\in\Omega$ and $y\in\Omega_{\setminus A}:=\prod_{p\notin A}I_p$ put
$x^y:=x[([n]\setminus A)\leftarrow y]$ and
\[G_A(x,y):=\prod_{q<r}\bigl[\alpha_q(x)\alpha_r(x^y)-\alpha_r(x)\alpha_q(x^y)\bigr].\]
The \emph{good set} $\cG\subseteq\Omega\times\Omega_{\setminus A}$ is the set of $(x^0,y)$ such that, with
$x^1:=(x^0)^y$: $\alpha_q(x^0)\ne0$ and $\alpha_q(x^1)\ne0$ for all $q$; $\det U_A(x^0_A)\ne0$; $\det U_B(x^0_B)\ne0$;
$c_a(x^0)\ne0$ and $c_a(x^1)\ne0$ for $a\in A$; and $G_A(x^0,y)\ne0$. It depends on $\Theta$ only. Under $\HSP$ it is
open and dense, and on it $M$ has $m$ simple real eigenvalues (Lemma~\ref{lem:GEN}).

In Lemmas~\ref{lem:EIG} and~\ref{lem:OUT} and in Theorem~\ref{thm:R1}, $F=F_\Theta$ on $\Omega$, $\Theta$ is analytic
with $\HSP$, $n\ge2m$, $(x^0,y)\in\cG$ and $x^1:=(x^0)^y$.

\begin{lemma}[Eigen-step]\label{lem:EIG}
$K[A,A](x^i)=U_A(x^0_A)\T D_\alpha(x^i)U_A(x^0_A)$ for $i=0,1$, and
\[M=K[A,A](x^0)K[A,A](x^1)^{-1}=U_A(x^0_A)\T\diag(r_q)\,U_A(x^0_A)\mT,\qquad r_q:=\alpha_q(x^0)/\alpha_q(x^1),\]
with $r_1,\dots,r_m$ pairwise distinct and nonzero. So the eigenvalues of $M$ are the $r_q$, simple and real, and the
eigenvector for $r_q$ is $(u_{q,a}(x^0_a))_{a\in A}$, unique up to scale.
\end{lemma}

\subsection{Closed formulas}

\paragraph{Normalisation.} Let $F\in C^2$ on an open box $\Omega'$ (no further hypothesis), let $A,B$ be disjoint
$m$-sets and $x^0,x^1\in\Omega'$ with $x^1_A=x^0_A$, and assume (D1), (D2) and that $M$ has $m$ simple eigenvalues.
Let $T$ be an eigenvector matrix of $M$, $W:=T^{-1}$ and $P^0:=W\,K[A,\cdot](x^0)$. Choose $r_j\in B$ with
$P^0_{j,r_j}\ne0$, and put $S:=\diag(1/P^0_{j,r_j})$, $b:=SP^0$, $b_A:=b[\cdot,A]$, $b_B:=b[\cdot,B]$.

\begin{lemma}[Closed forms]\label{lem:CLOSED}
In this setting, for $p\in[n]$ and $y$ with $x:=x^0[p\leftarrow y]\in\Omega'$ define
\begin{align*}
\text{(5$'$)}\quad p\notin A:&\quad\hat u_{\cdot,p}(y):=b_A\,K[A,A](x)^{-1}\,X[A,p](x)\qquad\text{when (D4) holds at }y;\\
\text{(6$'$)}\quad a\in A:&\quad\hat u_{\cdot,a}(y):=b_B\,X[A,B](x)^{-1}\,K[A,a](x)\qquad\text{when (D5) holds at }y,
\end{align*}
where $K[A,A](x)$ has the forced diagonal and $K[A,a](x)$ is the column with $d_a(x)$ at position $a$ and $X_{qa}(x)$
for $q\in A\setminus\{a\}$.
\begin{enumerate}[label=\textup{(\alph*)},itemsep=1pt]
\item \emph{(every $F$)} At $y=x^0_p$ both formulas give $\hat u_{\cdot,p}(x^0_p)=b_{\cdot,p}$. In particular
$\hat u_{j,r_j}(x^0_{r_j})=1$, $\hat U_A(x^0_A)=b_A$ and $\hat U_B(x^0_B)=b_B$.
\item \emph{(representable $F$)} If $F=F_\Xi$ on $\Omega'$ for a network $\Xi$ with at most $m$ nodes ($C^2$), then
wherever (5$'$) resp.\ (6$'$) is defined,
\[\hat u_{j,p}(y)=v_{\pi(j),p}(y)/\kappa_j,\qquad\kappa_j:=v_{\pi(j),r_j}(x^0_{r_j})\ne0,\]
with the permutation $\pi$ of Lemma~\ref{lem:CERT}(iii). Consequently $\hat N:=\hat U_A\mT g_A$ satisfies
$\hat N_j=\kappa_j\Psi'_{\pi(j)}(w_{\pi(j)})$.
\end{enumerate}
\end{lemma}

\begin{lemma}[Outer functions]\label{lem:OUT}
Put $\hat z_j(x):=\sum_p\int_{x^0_p}^{x_p}\hat u_{j,p}(t)\,dt$ $\bigl(=(z_{\pi(j)}(x)-z_{\pi(j)}(x^0))/\kappa_j\bigr)$ and,
where $\det\hat U_A(x_A)\ne0$, $\hat N(x):=\hat U_A(x_A)\mT g_A(x)$. Then $\hat N_j(x)=\kappa_j\Phi'_{\pi(j)}(z_{\pi(j)}(x))$;
the right-hand side is analytic on $\Omega$, and below $\hat N_j$ denotes this continuous extension. (The quotient itself can be
undefined: for $m=1$, $z=x_1^2+x_2^2$ and $A=\{1\}$, $\hat U_A=2x_1$ and $\hat N$ is $0/0$ on $x_1=0$.)
Define $\hat\Phi_j$ on $\hat z_j(\Omega)$ by $\hat\Phi_j(s):=\Phi_{\pi(j)}(\kappa_js+z_{\pi(j)}(x^0))+d_j$, with $d_j$ fixed
by $\hat\Phi_1(0)=F(x^0)$ and $\hat\Phi_j(0)=0$ ($j\ge2$). Then $\hat\Phi_j'(\hat z_j(x))=\hat N_j(x)$, so $\hat\Phi_j$
is computable from $F$ by $\hat\Phi_j(\hat z_j(x))=\hat\Phi_j(0)+\int_\gamma\hat N_j\,d\hat z_j$ along any path
$\gamma\subset\Omega$ from $x^0$ to $x$, in particular along a coordinate line, and
$\sum_jd_j=F(x^0)-\sum_q\Phi_q(z_q(x^0))=0$.
\end{lemma}

\subsection{The reconstruction theorem}

\emph{Exact data} means: the exact real values of $F(x^0)$, of $g$ and of the off-diagonal second derivatives of $F$
at the points used, exact real arithmetic, an exact real eigen-decomposition of $M$, and the exact one-dimensional integrals of
Lemma~\ref{lem:OUT}.

\begin{theorem}[Idealised exact-data reconstruction]\label{thm:R1}
Let $n\ge2m$ and $F=F_\Theta$ on $\Omega$ with $\Theta$ analytic satisfying $\HSP$. Run the construction of this
section (Lemmas~\ref{lem:FORCE}--\ref{lem:OUT}) with the pair $(A,B)$ on exact data. Then for every $(x^0,y)$ in the
open dense set $\cG$:
\begin{enumerate}[label=\textup{(\arabic*)},itemsep=1pt]
\item every quantity of the construction at the base data is defined: (D1), (D2), $M$ has $m$ simple real
eigenvalues, and each row of $P(x^0)$ has a nonzero entry in $B$;
\item for every $p$, $\hat u_{j,p}$ is defined on $I_p$ minus a discrete set and extends analytically to $I_p$, with
$\hat u_{j,p}=u_{\pi(j),p}/\kappa_j$;
\item the construction yields $\hat\Theta=(\hat\phi_{j,p},\hat\Phi_j)$, where
$\hat\phi_{j,p}(x_p):=\int_{x^0_p}^{x_p}\hat u_{j,p}(t)\,dt$, with
\[\hat\phi_{j,p}=\frac{\phi_{\pi(j),p}-\phi_{\pi(j),p}(x^0_p)}{\kappa_j},\qquad
\hat\Phi_j(s)=\Phi_{\pi(j)}\bigl(\kappa_js+z_{\pi(j)}(x^0)\bigr)+d_j,\quad\textstyle\sum_jd_j=0.\]
So $\hat\Theta\in\Gz\cdot\Theta$: in Definition~\ref{def:gauge} take the permutation $\pi^{-1}$ and, for $q=\pi(j)$,
$\lambda_q=1/\kappa_j$, $\beta_{q,p}=-\phi_{q,p}(x^0_p)/\kappa_j$ and $d_q=d_j$.
\end{enumerate}
Only $F(x^0)$, $g$ and off-diagonal second derivatives of $F$ are used ($C^2$ data). Each value $\hat u_{j,p}(y)$
with $y$ off the discrete set of item (2), and each value $\hat N(x)$ with every $x_a$ ($a\in A$) off these sets and
$\det\hat U_A(x_A)\ne0$, uses finitely many points; $\hat\phi_{j,p}$ is an integral along the $p$-th line through $x^0$, and
$\hat\Phi_j(\hat z_j(x))$ an integral of $\hat N_j\,d\hat z_j$ along a path from $x^0$ to $x$.
\end{theorem}

Theorem~\ref{thm:R1} is a statement about formulas evaluated on exact real data. It says nothing about finite
precision or about data that are only close to a network.

\begin{figure}[!htb]\centering\includegraphics[width=0.68\linewidth]{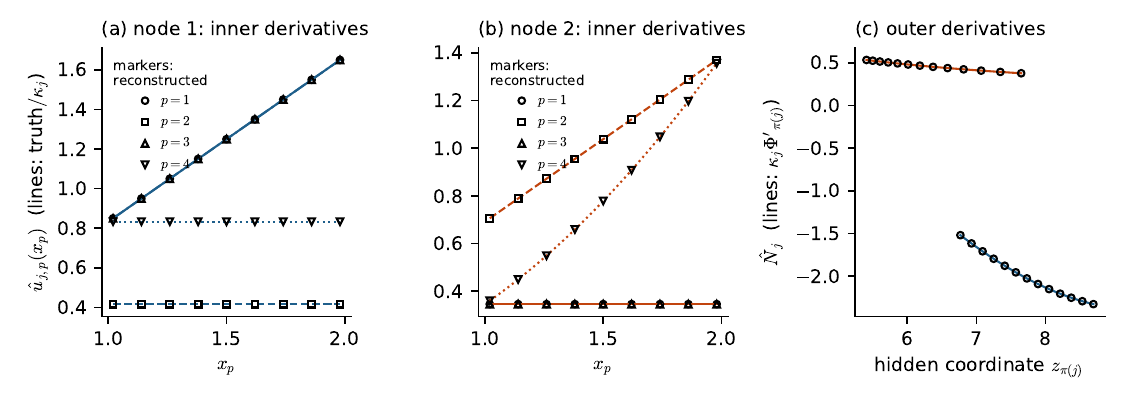}
\caption{The construction on Example~\ref{ex:recon}, in double precision. (a,b) Reconstructed inner derivatives
(markers) against the true ones divided by $\kappa_j$ (lines); maximal difference $4\times10^{-15}$ over
$4\times49\times2$ values. (c) Reconstructed outer derivatives against $\kappa_j\Phi'_{\pi(j)}$; maximal difference
$1.3\times10^{-15}$. The truth is used only to draw the lines.}\label{fig:recon}
\end{figure}

\begin{example}[Two nodes, four inputs]\label{ex:recon}
Take the example of Figure~\ref{fig:blocks} on $\Omega=(1,2)^4$, where $z_2>0$: $F=3\sin(z_1/3)+\log z_2$, $m=2$, $n=4$, $A=\{1,2\}$, $B=\{3,4\}$,
$x^0=(1.3,1.6,1.2,1.7)$ and $x^1=(1.3,1.6,1.8,1.1)$, so $x^1_A=x^0_A$. It satisfies $\HSP$; for instance
$c_1(x^0)=0.42258\ldots$ and $c_2(x^0)=0.36712\ldots$ (computed with 30 significant digits; five shown). In double precision the forced diagonal of the
core is $(-0.964902,-0.367711)$, equal to the true $\sum_q\alpha_qu_{q,a}^2$ to all printed digits, while the Hessian
diagonal is $(-2.7815,-0.0691)$. The eigenvalues of $M$ are $0.83049029$ and $1.82251419$, equal to the true ratios
$\alpha_q(x^0)/\alpha_q(x^1)$ (Lemma~\ref{lem:EIG}). The closed forms then return the inner and outer derivatives
(Figure~\ref{fig:recon}). This is an illustration in floating point, not a proof.
\end{example}

\section{Exact examples}\label{sec:exact}

We view each law below as a network on the open box $(0,\infty)^n$, where all its functions are analytic.
\begin{center}\small
\begin{tabular}{@{}lccl l@{}}\toprule
Name & $n$ & $m$ & Formula & Remark\\\midrule
II1 & 4 & 1 & $\sqrt{x_1^2+x_2^2+x_3^2+x_4^2}$ & relativistic-energy type\\
III2 & 4 & 2 & $-x_1x_2/x_3+x_4^2/(2x_2x_3^2)$ & two monomials; outside (A4$_m$)\\
III3 & 4 & 2 & $\sqrt{x_1^2+x_2^2}+\sqrt{x_3^2+x_4^2}$ & disjoint supports; outside (A4$_m$)\\
I1 & 4 & 2 & $\sqrt{\textstyle\sum_px_p^2}+x_1x_2x_3x_4$ & (A2), (A4$_m$)\\
I3 & 6 & 3 & $\sqrt{\textstyle\sum_px_p^2}+x_1\cdots x_6+1/(1+\textstyle\sum_px_p)$ & three nodes; (A2), (A4$_m$)\\\bottomrule
\end{tabular}
\end{center}
$\HSP$ holds for III2 by Example~\ref{ex:III2} and for III3 by Example~\ref{ex:disjoint}. I1 and I3 satisfy (A2)
and (A4$_m$) with $n\ge2m$ (inner functions $x_p^2$, $\log x_p$ and, for I3, $x_p$), so $\HSP$ holds for every pair
(Fact~\ref{fact:HM}).

\paragraph{The construction on exact data.} We ran the construction in SymPy, with exact derivatives and rational
base points, on I1, III2, III3, I3 and II1 ($m=1$); the script is \path{exploration/verify_exact_reconstruction.py}. Its inner-derivative
step is a ratio variant: off $A$, $\hat u_{j,p}(y)$ is a ratio of two entries of row $j$ of
$P(x^0[p\leftarrow y])$, which is proportional to $\nabla z_{\pi(j)}$ (Lemma~\ref{lem:CERT}(iii)); on $A$, the same
with $A$ and $B$ exchanged (this needs the forced diagonal on $B$ at $x^0$). The closed forms (5$'$), (6$'$) are not
used there; they were checked as exact identities for a generic two-node network with symbolic data
(\path{exploration/verify_closed_forms.py}). In every case the output is in $\Gz\cdot\Theta$:
$\hat u_{j,p}=u_{\pi(j),p}/\kappa_j$ identically in $y$, $\hat z_j=(z_{\pi(j)}-z_{\pi(j)}(x^0))/\kappa_j$ identically,
$\hat N_j=\kappa_j\Phi'_{\pi(j)}(z_{\pi(j)})$, and (E1), (E2) of Remark~\ref{rem:E} hold exactly at rational test
points. The residual $|F-\sum_j\hat\Phi_j(\hat z_j)|$ at random points is at most $2\times10^{-27}$ (largest logged
value $1.62\times10^{-27}$, law I3) with 30-digit quadrature; this residual is a numerical check.

\section{Related work}\label{sec:related}

The novelty statements below rest on literature searches made in December 2026 (arXiv, Crossref, zbMATH Open,
Semantic Scholar forward citations and web search).

\paragraph{KANs and their uniqueness.} KANs were introduced in \cite{LiuKAN2025}, following the superposition theorem of
Kolmogorov \cite{Kolmogorov1957} and its smooth variants \cite{BraunGriebel2009}. Our earlier work \cite{Fronzi2026}
proved uniqueness for $n\ge2m+2$ from mixed derivatives on three disjoint blocks of inputs. The revised version \cite{FronziStampfl2026rev}, which is submitted, lowers
this to $n\ge2m$, shows that $2m$ is sharp and that for $m\le n\le2m-2$ the number of nodes is not determined in general,
and studies the minimal number of nodes. Theorem~\ref{thm:R1ID} extends the block method to one
pair of blocks with sparse nodes. The companion software paper \cite{FronziStampflCPC2026} treats the same gauge group
for KANs of any depth, normalises the parameters to fix it, and tests local identifiability by the rank of the
Jacobian with the gauge directions removed. Our results are global, but only for depth two, and about equality on a
box, not on a finite data set. In statistics, Horowitz and Mammen \cite[Prop.~3.1]{HorowitzMammen2007} show that in
$F[m_1(x_1)+\dots+m_d(x_d)]$ the link and the components are determined after normalisation if all functions are
$C^1$, $F'>0$ and at least two components are nonconstant; our results concern sums of $m\ge2$ such terms.
Uniqueness of the parameters of networks with a fixed activation is the subject of
\cite{Sussmann1992,AlbertiniSontag1993,Fefferman1994,VlacicBolcskei2021}; in KANs the activations are themselves
unknown.

\paragraph{Additive index models and ridge functions.} The closest statistical result is Yuan \cite[Thm.~1]{Yuan2011}:
sums of ridge functions $\sum_jh_j(\alpha_j\T x)$ with \emph{linear} indices are identifiable if at most one ridge
function is linear (and orthogonal to the others), at most one is quadratic, and the index matrix has full column
rank. The exceptional role of linear and quadratic terms matches our (A1$'$) and (Q). The settings overlap only when
all inner functions are linear, $\phi_{q,p}(x_p)=a_{q,p}x_p$. Then (A4$_m$) fails for $m\ge2$, so Theorem~\ref{thm:M}
does not apply, but the hypotheses of Theorem~\ref{thm:R1ID} can hold. On this overlap Theorem~\ref{thm:R1ID} allows
competitors with non-linear inner functions, while Yuan's competitors are ridge sums and his hypotheses are weaker
(full column rank, no $n\ge2m$). Neither result implies the other in general. For sums $\sum_ig_i(h_i(x))$ with
\emph{fixed} inner functions $h_i$, uniqueness of the $g_i$ is treated in
\cite[Sec.~4.2]{Ismailov2020Notes}; here the inner functions are unknown too.

\paragraph{Learning from gradient and Hessian queries.} For $f(x)=\sum_ig_i(\langle a_i,x\rangle)$ with linearly
independent $a_i$, Fornasier, Vyb\'iral and Daubechies \cite[Thm.~1.1]{FornasierVybiralDaubechies2021} recover the $a_i$
approximately, with high probability, from finite differences of gradients and Hessians; see also
\cite{FornasierSchnassVybiral2012,TyagiCevher2014}. The query model is ours, but the indices are linear and the
recovery is approximate, probabilistic and uses an optimisation step.

\paragraph{Low rank plus diagonal.} Our central device is that the off-diagonal part of the Hessian is a low-rank
matrix $U\T D_\alpha U$ with an unknown diagonal. This is the structure of factor analysis, $\Sigma=\beta\beta\T+\Psi$
with $\Psi$ diagonal. As reported in \cite[Sec.~2]{Hosszejni2022FactorIdentifiability}, a theorem of Anderson and
Rubin \cite[Thm.~5.1]{AndersonRubin1956} shows that $\Psi$ is identified when, after deleting any row, the remaining
rows split into two blocks of rank $r$, which needs at least $2r+1$ rows. We need only $2m$ inputs because we also use
the gradient and a second evaluation point. This row-deletion condition is a matrix-level ancestor of our
off-diagonal-block argument, and this literature should be credited for the linear-algebra step.

\paragraph{Tensors and simultaneous diagonalisation.} The eigen-step (simple spectrum of $M=K(x^0)K(x^1)^{-1}$) is an
instance of the simultaneous-diagonalisation idea for three-way arrays of Leurgans, Ross and Abel
\cite{LeurgansRossAbel1993}; see also Kruskal \cite{Kruskal1977}. The closest method is the tensor decoupling of
$f(x)=W\,g(V\T x)$ with univariate $g_i$ and \emph{linear} inner maps: Jacobians \cite{Dreesen2015Decoupling} or also
Hessians \cite{DreesenDeGeeterIshteva2018} are collected at sample points and a CP decomposition returns $W$ and $V$;
uniqueness of that decomposition is sufficient for uniqueness of the model \cite[Sec.~2.5]{DreesenDeGeeterIshteva2018}.
But there the inner maps are linear, so the factor $V$ is the same at all points, whereas our $U(x)$
changes with $x$; and the full Hessian is used, whereas we use only its off-diagonal part. A multi-layer version is
\cite{DeJonghe2026}.

\paragraph{Novelty.} For (a) uniqueness of sums of nodes with sparse non-linear inner functions from one pair of
full-rank blocks, and (b) exact reconstruction of a shallow KAN with $m\ge2$ nodes from the gradient and the
off-diagonal second derivatives by linear algebra: \emph{no prior result located in the sources searched}. This is not
a claim that none exists: the ridge-function, tensor-decoupling and factor-analysis literatures are large. The searches included the two-node results of Section~\ref{sec:twonode}, with the same outcome.

\section{Limits and open questions}\label{sec:limits}

\emph{Fewer inputs.} For $m=2$, $n=3$, Question~\ref{q:n3exact} is open, and so is the expectation of
Remark~\ref{rem:tensor} that the exceptions fill an open set. For $m\le n\le2m-2$ the number of nodes itself is not
determined in general \cite{FronziStampfl2026rev}. This also follows from the proof of
Proposition~\ref{prop:sharp}, whose Step 1 needs only distinct $\nu_i$: with $m$ of the $n$ nodes as $\lambda_q$ and the
other $n-m$ as $\mu_j$, Steps 2 and 3 give $\Theta$ on $(1,2)^n$ with (A2), (A4$_m$) and a competitor with $n-m$
exponential nodes and one affine node (node $n-m+1$), so with $n-m+1\le m-1$ nodes; Step 4 is not needed. \emph{Degenerate sparse networks.} If (IND$_A$) fails on both sides of every
valid pair, we have no result; we expect non-identifiable networks among sums of monomials, but do not prove this.
\emph{Exact data only.} Theorem~\ref{thm:R1} is about exact real data; for a trained network one needs an independent
bound on its derivative error.

\appendix

\section{Proof of Theorem~\ref{thm:R1ID}}\label{app:R1ID}

The idea: the construction of Section~\ref{sec:R} depends on $F$ only, and both $\Theta$ and $\Xi$ are read off the
same eigenvector matrix $T$. So its outputs, computed once, are normalised copies of both networks.

\begin{proof}
Choose $(x^0,y)\in\cG$ with $x^0\in\Omega'$ and $y\in\prod_{p\notin A}I'_p$, so that $x^1\in\Omega'$; this is possible
because $\cG$ is open and dense (Lemma~\ref{lem:GEN}). Since $\Omega'$ is a box, the lines $x^0[p\leftarrow t]$,
$t\in I'_p$, stay in $\Omega'$. Evaluate the construction of Theorem~\ref{thm:R1} on the exact data of $F$, with all
evaluation points in $\Omega'$.

By Theorem~\ref{thm:R1}, the outputs are the normalised quantities of $\Theta$, with permutation $\pi$ and scales $\kappa$. By
Lemma~\ref{lem:CERT}(i)--(iii) (forced core and eigenvectors) and Lemma~\ref{lem:CLOSED}(b) (inner derivatives by the closed
forms), applied to $\Xi$ on $\Omega'$, the same outputs are the normalised quantities
of $\Xi$, with a permutation $\pi_\Xi$ and scales $\kappa^\Xi$:
\[\hat u_{j,p}=u_{\pi(j),p}/\kappa_j=v_{\pi_\Xi(j),p}/\kappa^\Xi_j\quad\text{on }I'_p.\]
For $\Theta$ both sides are analytic. For $\Xi$ the identity holds off discrete sets, and $v_{\pi_\Xi(j),p}$ is continuous, so it
holds on all of $I'_p$. Put $\sigma:=\pi_\Xi\circ\pi^{-1}$ and $\lambda_q:=\kappa^\Xi_j/\kappa_j$ for $q=\pi(j)$. Then
$v_{\sigma(q),p}=\lambda_qu_{q,p}$; integrating gives $\psi_{\sigma(q),p}=\lambda_q\phi_{q,p}+\beta_{q,p}$.

Outer functions. Let $\Omega'_0:=\{x\in\Omega':\det\hat U_A(x_A)\ne0\}$, where $\hat N=\hat U_A\mT g_A$ is defined. On
$\Omega'_0$, Lemma~\ref{lem:OUT} gives $\hat N_j=\kappa_j\Phi'_{\pi(j)}(z_{\pi(j)})$, and Lemma~\ref{lem:CLOSED}(b), applied to $\Xi$,
gives $\hat N_j=\kappa^\Xi_j\Psi'_{\pi_\Xi(j)}(w_{\pi_\Xi(j)})$. Hence
$\Psi'_{\sigma(q)}(w_{\sigma(q)})=\lambda_q^{-1}\Phi_q'(z_q)$ on $\Omega'_0$. Since $\hat u_{j,p}=u_{\pi(j),p}/\kappa_j$, we have $\det\hat U_A=\pm\bigl(\prod_j\kappa_j\bigr)^{-1}\det U_A$, and
$\det U_A$ is analytic with $\det U_A\nz$ (because $(A,B)$ is a valid pair), so the set
$\Omega'_0$ is open and dense in $\Omega'$; both sides are continuous on $\Omega'$
($\Psi_j\in C^2$, $\Phi_q$ analytic), so the identity holds on all of $\Omega'$.
So $t\mapsto\Psi_{\sigma(q)}(\lambda_qt+\beta_q)-\Phi_q(t)$ has zero derivative on the interval $z_q(\Omega')$
(Lemma~\ref{lem:Z}) and is a constant $d_q$; the constants sum to $0$ because $F_\Xi=F_\Theta$. Every node of $\Xi$ is genuine:
$\gamma(x^1)\ne0$ by Lemma~\ref{lem:CERT}(ii). If $\Xi$ is analytic on $\Omega$ (with $F_\Xi=F_\Theta$ on $\Omega'$ only), then
$F_\Xi=F_\Theta$ on $\Omega$ by the identity theorem. The inner relations come first: each
$\psi_{\sigma(q),p}-\lambda_q\phi_{q,p}-\beta_{q,p}$ is analytic on $I_p$ and vanishes on $I'_p$, so it vanishes on $I_p$; hence
$w_{\sigma(q)}=\lambda_qz_q+\beta_q$ on $\Omega$. Then $t\mapsto\Psi_{\sigma(q)}(\lambda_qt+\beta_q)-\Phi_q(t)-d_q$ is analytic on the
open interval $J_q\cap\lambda_q^{-1}(\tilde J_{\sigma(q)}-\beta_q)$, where $J_q$ and $\tilde J_j$ are the open domains of $\Phi_q$ and
$\Psi_j$. This interval contains $z_q(\Omega)$, which need not be open ($\phi(t)=t^2$ on $(-1,1)$ has image $[0,1)$). The function
vanishes on the nondegenerate interval $z_q(\Omega')$, so it vanishes on that open interval and in particular on $z_q(\Omega)$. Applying the argument with $\Omega$ replaced by an open sub-box gives
hereditary identifiability.
\end{proof}

\paragraph{Dependencies.} The proof uses Lemmas~\ref{lem:H}, \ref{lem:FORCE}, \ref{lem:CERT}, \ref{lem:Z},
\ref{lem:RATp}, \ref{lem:GEN}, \ref{lem:EIG}, \ref{lem:CLOSED}, \ref{lem:OUT} and Theorem~\ref{thm:R1}.

\paragraph{Where each hypothesis is used.} $n\ge2m$: the forcing lemma needs $2m$ indices, and Lemma~\ref{lem:RATp}
needs an $m$-set outside $A$. (A1$'$): $\alpha\nz$, hence invertibility of $K[A,A]$, nonzero eigenvalues and nonzero
line denominators. (Q): only the simple spectrum of $M$ (Lemma~\ref{lem:RATp}). Valid pair: $\det K[A,A]\nz$,
$\det X[A,B]\nz$. (IND$_A$): $c_a\nz$, on $A$ and on the lines. (IND$_B$): never. Analyticity of $\Theta$: removable
singularities of $\hat u$, continuation of $\hat\Phi$, general position; of the competitor only to pass from $\Omega'$
to $\Omega$ in Theorem~\ref{thm:R1ID}. Order of quantifiers: $\Theta$ first; $\cG$ depends on $\Theta$ only; base data
in $\cG$; competitors arbitrary afterwards.

\section{Proofs for Section~\ref{sec:R}}\label{app:R}

We first state three lemmas that are used only in the proofs, then two remarks. The notation $x^y$,
$\Omega_{\setminus A}$, $G_A$ and $\cG$ is that of Section~\ref{sec:R}.

\begin{lemma}[Distinct ratios with $x_A$ fixed]\label{lem:RATp}
Assume \textup{(A1$'$)}, \textup{(Q)} and $\det U_B\nz$ for an $m$-set $B\subseteq[n]\setminus A$. Then
$G_A\nz$ on the connected set $\Omega\times\Omega_{\setminus A}$.
\end{lemma}

\begin{lemma}[The good set]\label{lem:GEN}
Assume $\HSP$. Then $\cG$ is open and dense in $\Omega\times\Omega_{\setminus A}$, and on $\cG$ the matrix $M$ has
$m$ simple real eigenvalues.
\end{lemma}

\begin{lemma}\label{lem:Z}
Under \textup{(A1$'$)} and a valid pair: every row of $U_A$ and of $U_B$ is $\nz$, every $z_q$ is nonconstant,
$z_q(\Omega')$ is a nondegenerate interval for every open box $\Omega'$, and $\alpha_q\nz$.
\end{lemma}

\begin{remark}[The closed forms along the lines]\label{rem:lines}
Neither formula (5$'$), (6$'$) uses a second eigen-step, the forcing on $B$, (IND$_B$), or the Hessian diagonal. Under
$\HSP$ and $(x^0,y)\in\cG$ the functions of $y$ in (D4), (D5) are analytic and nonzero at $y=x^0_p$, so they vanish only
on discrete sets. Note that $\det K[A,A](x)=\det U_A(x^0_A)^2\prod_q\alpha_q(x)$ and
$\det X[A,B](x)=\det U_A(x_A)\prod_q\alpha_q(x)\det U_B(x^0_B)$ along these lines.
\end{remark}

\begin{remark}[Two further identities]\label{rem:E}
In the setting of Lemma~\ref{lem:CLOSED}(b), for $j\in[m]$ and $p\in[n]$,
\[\text{(E1)}_p:\ g_p-\textstyle\sum_j\hat u_{j,p}\hat N_j=0\ \ (p\notin A),\qquad
\text{(E2)}_{j,p}:\ \partial_p\hat N_j\,\hat u_{j,r_j}-\partial_{r_j}\hat N_j\,\hat u_{j,p}=0\ \ (p\ne r_j),\]
(E1) wherever its terms are computed and (E2) where $\hat N$ is differentiable. They are not used in the proofs;
Section~\ref{sec:exact} uses them as checks.
\end{remark}

\begin{proof}[Proof of Lemma~\ref{lem:FORCE}]
(i) $\det Z_a(t)$ is affine in $t$. Its coefficient of $t$ is the cofactor of position $(m+1,m)$, which is
$(-1)^{2m+1}\det[X[C,S]\,|\,g_C]$; this gives the formula for $c_a$. By Lemma~\ref{lem:H}, $Z_a((K_\Xi)_{aa}(x))$ is a submatrix
of $[K_\Xi\,|\,g]$, so its determinant vanishes by Lemma~\ref{lem:RK}: $\det Z_a(0)+(K_\Xi)_{aa}c_a=0$.
(ii) $[X[C,S]\,|\,g_C]=U_C\T[D_\alpha U_S\,|\,N]$, and moving $N$ to the front costs $(-1)^{m-1}$.
\end{proof}

\begin{proof}[Proof of Lemma~\ref{lem:CERT}]
(i) Lemma~\ref{lem:FORCE}(i) for each $a\in A$ and Lemma~\ref{lem:H} off the diagonal. (ii)
$K[A,A](x^1)=V_A(x^1_A)\T D_\gamma(x^1)V_A(x^1_A)$ and $x^1_A=x^0_A$; a nonzero determinant makes both factors invertible; insert.
(iii) $M=V_A\T\Lambda V_A\mT$ with $\Lambda$ diagonal, so the columns of $V_A\T$ are $m$ independent eigenvectors. When the
eigenvalues are simple, every eigenvector is a multiple of one of them, so $T=V_A\T\Pi\Sigma$. Then
$T^{-1}V_A(x_A)\T=\Sigma^{-1}\Pi\T$ for $x_A=x^0_A$, and $K[A,\cdot]=V_A\T D_\gamma V$ by (i) and Lemma~\ref{lem:H}.
\end{proof}

\begin{proof}[Proof of Lemma~\ref{lem:Z}]
$\det U_A\nz$ forces every row $\nz$, so some $u_{q,a}\nz$ and $z_q$ is nonconstant; $z_q(\Omega')$ is then a nondegenerate
interval. $\Phi_q''\nz$ on $J_q$ has isolated zeros, so $\alpha_q\nz$.
\end{proof}

\begin{proof}[Proof of Lemma~\ref{lem:RATp}]
Suppose the factor $(q,r)$ vanishes identically. Choose $x$ with $\alpha_q(x)\alpha_r(x)\ne0$ and $\det U_B(x_B)\ne0$, and put
$c:=\alpha_q(x)/\alpha_r(x)\ne0$. Then $\alpha_q(x^y)=c\,\alpha_r(x^y)$ for all $y$. As $y$ varies with $x_A$ fixed, the Jacobian of
$y\mapsto(z_q(x^y),z_r(x^y))$ contains the columns $B$ of rows $q,r$ of $U$, which are independent near $x_B$; so its image
contains an open set $O\subseteq\R^2$. Hence $\Phi_q''(s)=c\,\Phi_r''(t)$ on $O$; differentiating in $s$ and in $t$ gives
$\Phi_q'''=\Phi_r'''=0$ on open intervals, hence on $J_q$, $J_r$. Both are polynomials of degree $\le2$, against (Q). Each factor
is $\nz$, so the product is $\nz$.
\end{proof}

\begin{proof}[Proof of Lemma~\ref{lem:GEN}]
Each function in the definition of $\cG$ is analytic on the connected set $\Omega\times\Omega_{\setminus A}$ and $\nz$: $\alpha_q$ by
Lemma~\ref{lem:Z}; the determinants by the valid pair; $c_a=\pm\det U_B\cdot\Delta_{A\setminus a}$ (Lemma~\ref{lem:FORCE}(ii)) by
the valid pair and (IND$_A$); $G_A$ by Lemma~\ref{lem:RATp}. General position gives open and dense. Simplicity: Lemma~\ref{lem:EIG}.
\end{proof}

\begin{proof}[Proof of Lemma~\ref{lem:EIG}]
Lemma~\ref{lem:FORCE}(i) ($\Theta$ is a network; $c_a(x^i)\ne0$ on $\cG$) and Lemma~\ref{lem:H}; $x^1_A=x^0_A$. On $\cG$,
$\det U_A(x^0_A)\ne0$ and $\alpha(x^1)\ne0$. $MU_A(x^0_A)\T e_q=r_qU_A(x^0_A)\T e_q$; the $r_q$ are distinct because
$G_A(x^0,y)\ne0$.
\end{proof}

\begin{proof}[Proof of Lemma~\ref{lem:CLOSED} and Remark~\ref{rem:E}]
(a) $b=SWK[A,\cdot](x^0)$. For $p\notin A$, $K[A,p]=X[A,p]$ and, for $a\in A$,
\begin{align*}
b_AK[A,A](x^0)^{-1}X[A,p](x^0)&=SWK[A,A](x^0)K[A,A](x^0)^{-1}K[A,p](x^0)=b_{\cdot,p},\\
b_BX[A,B](x^0)^{-1}K[A,a](x^0)&=SWX[A,B](x^0)X[A,B](x^0)^{-1}K[A,a](x^0)=b_{\cdot,a}.
\end{align*}

(b) By Lemma~\ref{lem:CERT}(iii), $T=V_A(x^0_A)\T\Pi\Sigma$ and $P^0=\Sigma^{-1}\Pi\T D_\gamma(x^0)V(x^0)$. Since
$P^0_{j,r_j}=\sigma_j^{-1}\gamma_{\pi(j)}(x^0)\kappa_j\ne0$, we have $\kappa_j\ne0$ and $b=K_\kappa^{-1}\Pi\T V(x^0)$ with
$K_\kappa:=\diag(\kappa_j)$.
For $p\notin A$, $x=x^0[p\leftarrow y]$ has $x_A=x^0_A$. By Lemma~\ref{lem:CERT}(i) and Lemma~\ref{lem:H},
$K[A,A](x)=V_A(x^0_A)\T D_\gamma(x)V_A(x^0_A)$ and $X[A,p](x)=V_A(x^0_A)\T D_\gamma(x)v_p(y)$. $\det K[A,A](x)\ne0$ makes $D_\gamma(x)$
and $V_A(x^0_A)$ invertible, so $K[A,A](x)^{-1}X[A,p](x)=V_A(x^0_A)^{-1}v_p(y)$ and $\hat u_{\cdot,p}(y)=K_\kappa^{-1}\Pi\T v_p(y)$.
For $a\in A$, $x=x^0[a\leftarrow y]$ has $x_B=x^0_B$. By Lemma~\ref{lem:H}, $X[A,B](x)=V_A(x_A)\T D_\gamma(x)V_B(x^0_B)$, and
$\det X[A,B](x)\ne0$ makes the three factors invertible. By Lemma~\ref{lem:FORCE}(i) for the entry $a$ and Lemma~\ref{lem:H} for the
others, $K[A,a](x)=V_A(x_A)\T D_\gamma(x)v_a(y)$. So $X[A,B](x)^{-1}K[A,a](x)=V_B(x^0_B)^{-1}v_a(y)$ and
$\hat u_{\cdot,a}(y)=K_\kappa^{-1}\Pi\T v_a(y)$.
Hence $\hat U=K_\kappa^{-1}\Pi\T V$ on the computed columns. Then $\hat N=\hat U_A\mT g_A=K_\kappa\Pi\T V_A\mT V_A\T N_\Xi
=K_\kappa\Pi\T N_\Xi$. For Remark~\ref{rem:E}: $\hat U_p\T\hat N=v_p\T N_\Xi=g_p$ (E1), and $\partial_p\hat N_j=\kappa_j\gamma_{\pi(j)}v_{\pi(j),p}$, so
$\partial_p\hat N_j\,\hat u_{j,p'}=\gamma_{\pi(j)}v_{\pi(j),p}v_{\pi(j),p'}$ is symmetric in $(p,p')$ (E2).
\end{proof}

\begin{proof}[Proof of Lemma~\ref{lem:OUT}]
$\hat U=K_\kappa^{-1}\Pi\T U$ (Lemma~\ref{lem:CLOSED}(b) with $\Xi=\Theta$) and $g=U\T N$ (Lemma~\ref{lem:H}), so
$\hat N=K_\kappa\Pi\T U_A\mT U_A\T N=K_\kappa\Pi\T N$. The remaining claims follow by the chain rule.
\end{proof}

\begin{proof}[Proof of Theorem~\ref{thm:R1}]
(1) Lemmas~\ref{lem:GEN} and~\ref{lem:EIG}; for the last claim, $P(x^0)[\cdot,B]=W\,X[A,B](x^0)$ is invertible by (D2), so
every row of $P(x^0)$ has a nonzero entry in $B$. (2), (3) Lemma~\ref{lem:CERT}(iii) with $\Xi=\Theta$, Lemma~\ref{lem:CLOSED}(b)
with $\Xi=\Theta$, Remark~\ref{rem:lines} and Lemma~\ref{lem:OUT}. The exceptional sets are zero sets of analytic functions of one
variable that are nonzero at $x^0_p$, hence discrete.
\end{proof}

\section{Two lemmas and the sharpness example from the revised version of the earlier work}\label{app:paper1}

Lemmas~\ref{lem:GM} and~\ref{lem:IND} are the lemmas ``Generalised minors'' and ``Independence of the gradient data''
of the revised version \cite{FronziStampfl2026rev} of \cite{Fronzi2026}, reproduced here for completeness, because
that version is not yet public. The appendix ends with the proof of Proposition~\ref{prop:sharp} from the same
source. We give the proofs of the two lemmas in the notation of this paper, with some steps written out in
more detail. The two lemmas are used only in the proof of Fact~\ref{fact:HM}, and they use only (A1$'$), (A4$_m$), the
inverse function theorem and the general-position facts of Section~\ref{sec:setting}. The source states them for
$m\ge2$; the proofs below also cover $m=1$. Throughout this appendix $\Theta$ is an analytic network with $m$ nodes on
$\Omega$.

\paragraph{Linear fullness.} (A4$_m$) holds if and only if, for every $p$, $u_{1,p},\dots,u_{m,p}$ are linearly
independent on $I_p$. Indeed, a relation $c_0+\sum_qc_q\phi_{q,p}\equiv0$ with $c\ne0$ gives $\sum_qc_qu_{q,p}\equiv0$;
a relation $\sum_qc_qu_{q,p}\equiv0$ gives $\sum_qc_q\phi_{q,p}\equiv\text{const}$; and a relation with $c=0$ forces
$c_0=0$. By analyticity, a linear relation that holds on an open subinterval $I'\subseteq I_p$ holds on $I_p$. Hence,
under (A4$_m$), for every $Q\subseteq[m]$ and every open subinterval $I'\subseteq I_p$, the functions
$(u_{q,p})_{q\in Q}$ are linearly independent on $I'$. So the vectors $(u_{q,p}(t))_{q\in Q}$, $t\in I'$, span $\R^Q$:
otherwise a nonzero $c\in\R^Q$ orthogonal to all of them would give a relation. We say that the rows $Q$ of $U_p$ are
\emph{linearly full} on $I'$.

\begin{lemma}[Generalised minors {\cite{FronziStampfl2026rev}}]\label{lem:GM}
Assume \textup{(A4$_m$)}. Let $0\le k\le m$, let $s_1,\dots,s_k\in[n]$ be distinct, let $e_1,\dots,e_{m-k}\in\R^m$ be
linearly independent constant vectors, and let $I'_{s_i}\subseteq I_{s_i}$ be open subintervals. Then
$\det[U_{s_1},\dots,U_{s_k},e_1,\dots,e_{m-k}]\nz$ on $\prod_iI'_{s_i}$. Moreover, for every $Q\subseteq[m]$ with $|Q|=k$,
the $k\times k$ minor of $[U_{s_1},\dots,U_{s_k}]$ on the rows $Q$ is $\nz$ on $\prod_iI'_{s_i}$.
\end{lemma}
\begin{proof}
Let $E_0:=\spn(e_1,\dots,e_{m-k})$, of dimension $m-k$. For $i=1,\dots,k$, let $E_{i-1}$ have dimension $m-k+i-1<m$.
Since $U_{s_i}$ is linearly full on $I'_{s_i}$, there is $t_i\in I'_{s_i}$ with $U_{s_i}(t_i)\notin E_{i-1}$; put
$E_i:=E_{i-1}+\R\,U_{s_i}(t_i)$, of dimension $m-k+i$. Then $E_k=\R^m$, so the $m$ vectors
$U_{s_1}(t_1),\dots,U_{s_k}(t_k),e_1,\dots,e_{m-k}$ are linearly independent, and the determinant is nonzero at the point
$x_{s_i}=t_i$ of $\prod_iI'_{s_i}$. The $t_i$ can be chosen one after the other because the $s_i$ are distinct, so each
column depends on its own variable. For the minor on the rows $Q$, apply the same argument in $\R^Q$ to the vectors
$(u_{q,s_i})_{q\in Q}$, which are linearly full on $I'_{s_i}$, with $k$ columns and no constant vectors.
\end{proof}

\paragraph{Consequences.} Assume (A4$_m$).
(a) $\det U_A\nz$ for every $m$-set $A$, also on every open box ($k=m$).
(b) For every $(m-1)$-set $S$, every constant $e\ne0$ and all open subintervals $I'_s\subseteq I_s$,
$\det[U_S\,|\,e]\nz$ on $\prod_{s\in S}I'_s$ ($k=m-1$).
(c) $u_{q,p}\nz$ for all $q,p$ ($k=1$, $Q=\{q\}$). So $z_q$ is nonconstant on every open box $W\subseteq\Omega$, and
$z_q(W)$ is a nondegenerate interval.
(d) Let $|T|\ge m$, let $W=\prod_pW_p\subseteq\Omega$ be an open box, and fix $x_p\in W_p$ for $p\notin T$. Then the
image of $\prod_{p\in T}W_p$ under $x_T\mapsto(z_q(x))_{q\le m}$ contains an open box of $\R^m$. Indeed, choose an
$m$-set $T'\subseteq T$; by (a) there is $x_{T'}\in\prod_{p\in T'}W_p$ with $\det U_{T'}(x_{T'})\ne0$; fix the
coordinates in $T\setminus T'$ in their sides. The map $x_{T'}\mapsto z(x)$ has Jacobian $U_{T'}(x_{T'})$, invertible at
that point, so by the inverse function theorem its image contains a neighbourhood of the image point.

\begin{lemma}[Independence of the gradient data {\cite{FronziStampfl2026rev}}]\label{lem:IND}
Assume \textup{(A1$'$)}, \textup{(A4$_m$)} and $n\ge2m-1$. Then $\Delta_S=\det[N\,|\,D_\alpha U_S]\nz$ on $\Omega$ for
every $(m-1)$-set $S$.
\end{lemma}
\begin{proof}
First, $\alpha_q\nz$: by (c), $z_q(\Omega)$ is a nondegenerate interval in $J_q$, and $\Phi_q''$ is analytic and $\nz$
on $J_q$ by (A1$'$), so its zeros are isolated and it does not vanish on all of $z_q(\Omega)$. By general position
there is an open box $W=\prod_pW_p\subseteq\Omega$ on which $\alpha_q\ne0$ for all $q$. Suppose $\Delta_S\equiv0$.

For each $q$, $z_q(W)$ is an interval on which $\Phi_q''\ne0$. Let $J^W_q$ be the connected component of
$\{s\in J_q:\Phi_q''(s)\ne0\}$ that contains $z_q(W)$; it is an open interval, and $R_q:=\Phi_q'/\Phi_q''$ is analytic on
it. On $W$ we have $N=D_\alpha\rho$ with $\rho_q(x):=R_q(z_q(x))$, so $\Delta_S=(\prod_q\alpha_q)\det[\rho\,|\,U_S]$ and
$\det[\rho\,|\,U_S]\equiv0$ on $W$. Expanding along the first column, $\sum_q\rho_q(x)L_q(x_S)=0$ on $W$, where
$L_q$ is $(-1)^{q+1}$ times the minor of $U_S$ on the rows $[m]\setminus\{q\}$ (for $m=1$, $L_1=1$). By
Lemma~\ref{lem:GM} (rows $[m]\setminus\{q\}$, $k=m-1$), $L_q\nz$ on $\prod_{s\in S}W_s$; by general position fix
$x^\ast_S$ there with $L^\ast_q:=L_q(x^\ast_S)\ne0$ for all $q$. The set $T:=[n]\setminus S$ has $n-m+1\ge m$ elements, so by
(d) the image of $\prod_{p\in T}W_p$ under $x_T\mapsto z(x^\ast_S,x_T)$ contains an open box $Z_1\times\dots\times Z_m$,
with $Z_q\subseteq z_q(W)\subseteq J^W_q$. There $\sum_qL^\ast_qR_q(s_q)=0$ for all $(s_1,\dots,s_m)$. Differentiating in
$s_q$ gives $R_q'=0$ on $Z_q$, so $R_q$ is a constant $r_q$ on $Z_q$ and, by analyticity, on $J^W_q$. If $r_q=0$, then
$\Phi_q'=0$ on $J^W_q$, so $\Phi_q''=0$ there, which is impossible; so $r:=(r_q)_q\ne0$. Hence $\rho\equiv r$ on $W$ and
$\det[r\,|\,U_S(x_S)]=0$ for all $x_S\in\prod_{s\in S}W_s$, against consequence (b).
\end{proof}

\paragraph{Sharpness at $n=2m-1$.} The proof of Proposition~\ref{prop:sharp} below is the construction of
\cite{FronziStampfl2026rev}, written out in our notation. It uses no result from outside this appendix. For $m=2$ and the nodes $(\lambda_1,\lambda_2,\mu_1)=(0,1,\frac12)$,
the identity divided by~2 is that of Proposition~\ref{prop:emult}. The identity \eqref{eq:dd} and the claims of the proof were also checked in exact
arithmetic for $m=2,3,4$ (\path{exploration/verify_sharpness_family.py}, log
\path{exploration/verify_sharpness_family.log}).

\begin{proof}[Proof of Proposition~\ref{prop:sharp}]
Let $m\ge2$ and $n=2m-1$. Let $\nu_1,\dots,\nu_n\ge0$ be distinct and $\varepsilon_i:=1/\prod_{l\ne i}(\nu_i-\nu_l)$, so
$\varepsilon_i\ne0$.

\emph{Step 1: an identity.} As polynomials in $y=(y_1,\dots,y_n)$,
\begin{equation}\label{eq:dd}
\sum_{i=1}^n\varepsilon_i\prod_{p=1}^n(y_p+\nu_i)=\sum_{p=1}^ny_p+\sum_{i=1}^n\nu_i.
\end{equation}
Indeed, $\prod_p(y_p+\nu)=\sum_{k=0}^ne_k(y)\,\nu^{n-k}$, with $e_k$ the elementary symmetric polynomials. So the
coefficient of $e_k(y)$ on the left is $\delta_d:=\sum_i\varepsilon_i\nu_i^d$ with $d=n-k$. By Lagrange interpolation,
$\delta_d$ is the coefficient of $t^{n-1}$ in the polynomial of degree $\le n-1$ that agrees with $t^d$ at
$\nu_1,\dots,\nu_n$. For $d\le n-1$ this polynomial is $t^d$, so $\delta_d=0$ for $d\le n-2$ and $\delta_{n-1}=1$. For
$d=n$ it is $t^n-\prod_l(t-\nu_l)$, so $\delta_n=\sum_l\nu_l$. Hence the left side is $e_1(y)+\sum_l\nu_l$.

\emph{Step 2: two networks with the same function.} Split the $n$ nodes $\nu_i$ into $\lambda_1,\dots,\lambda_m$
and $\mu_1,\dots,\mu_{m-1}$, and write $\varepsilon_{\lambda_q}$, $\varepsilon_{\mu_j}$ for the corresponding coefficients. On
$\Omega=(1,2)^n$ let $\Theta$ have $\phi_{q,p}(y)=\log(y+\lambda_q)$ and $\Phi_q(t)=\varepsilon_{\lambda_q}e^t$, so that
$F_\Theta=\sum_q\varepsilon_{\lambda_q}\prod_p(y_p+\lambda_q)$. Let $\Xi$ have the $m-1$ nodes
$\psi_{j,p}(y)=\log(y+\mu_j)$, $\Psi_j(t)=-\varepsilon_{\mu_j}e^t$ ($j\le m-1$), and the node $\psi_{m,p}(y)=y$,
$\Psi_m(t)=t+\sum_i\nu_i$. All functions are analytic, since $y+\nu_i>0$ on $(1,2)$. By \eqref{eq:dd},
$F_\Xi=F_\Theta$ on $\Omega$, and $\Xi$ has $m$ nodes.

\emph{Step 3: the hypotheses.} (A2): $\Phi_q'''=\varepsilon_{\lambda_q}e^t\ne0$. (A4$_m$): by linear fullness it
suffices that $u_{q,p}(y)=1/(y+\lambda_q)$, $q\le m$, are linearly independent on $(1,2)$. A relation
$\sum_qc_q/(y+\lambda_q)=0$ on $(1,2)$ is an identity of rational functions; its residue at the simple pole
$-\lambda_q$ is $c_q$, so every $c_q=0$.

\emph{Step 4: $\Xi\notin\Gz\cdot\Theta$.} Each $z_q$ is nonconstant ($\partial_pz_q=1/(y_p+\lambda_q)\ne0$), so
$z_q(\Omega)$ is a nondegenerate interval. If $\Xi\in\Gz\cdot\Theta$, Definition~\ref{def:gauge} with
$q:=\pi^{-1}(m)$ gives $\Psi_m(\ell_qs+\beta_q)=\Phi_q(s)+d_q$ for $s\in z_q(\Omega)$, where $\ell_q\ne0$ is the
scale that Definition~\ref{def:gauge} calls $\lambda_q$. The left side is affine in $s$,
so its second derivative vanishes there, while $\Phi_q''(s)=\varepsilon_{\lambda_q}e^s\ne0$. This is a contradiction.
(Also, node $m$ of $\Xi$ is not genuine, since $\Psi_m''\equiv0$.) So $\Theta$ is not identifiable.
\end{proof}

\section*{Code and data}
\addcontentsline{toc}{section}{Code and data}
The code repository \url{https://github.com/fronzi/kan-uniqueness} (MIT licence; commit \texttt{c074f8b}) contains a Lean~4 proof of Theorem~\ref{thm:M}, the exact checks of the
examples and constructions, the computations used in the proof of Theorem~\ref{thm:explin}, and the script of the
figures. Section~\ref{app:code} of the Supplementary Material lists the files.

\bibliographystyle{plainnat}
\bibliography{kan_uniqueness_refs}

\end{document}